%% file: main.tex
\documentclass{article}

\usepackage[T1]{fontenc}
\usepackage[utf8]{inputenc}
\usepackage{microtype}
\usepackage{graphicx}
\usepackage{subcaption}
\usepackage{booktabs}
\usepackage{xurl}
\usepackage{hyperref}

\usepackage[preprint]{icml2027}
\hypersetup{pdfsubject={Preprint}}

\usepackage{amsmath,amssymb,mathtools}
\usepackage{tabularx}
\usepackage{multirow}
\usepackage{inconsolata}

\newcommand{\sys}{\textup{\textsc{KV-Cheese}}}
\newcommand{\fullkv}{\textup{\textsc{Full-KV}}}
\DeclareRobustCommand{\kvbase}{\sys{} (Base)}
\DeclareRobustCommand{\kvdual}{\sys{} (Dual-Delta)}

\icmltitlerunning{KV-Cheese: Proactive Learned KV Eviction for Long-Horizon Agents}

\begin{document}

\twocolumn[
\icmltitle{KV-Cheese: Proactive Learned KV Eviction for Long-Horizon Agents}

\begin{icmlauthorlist}
\icmlauthor{Wenhui Sun}{thu}
\icmlauthor{Ming Zhao}{thu}
\icmlauthor{Jianhua Lu}{thu}
\end{icmlauthorlist}

\icmlaffiliation{thu}{Tsinghua University, Beijing, China}
\icmlcorrespondingauthor
  {{Jianhua Lu}. For technical inquiries, please contact
   {Wenhui Sun}}
  {{sunwenhu21@mails.tsinghua.edu.cn}}

\icmlkeywords{KV Cache Eviction, Long-Horizon Agents, LLM Serving, Sparse Attention, Prefix Caching}

\vskip 0.3in
]

\printAffiliationsAndNotice{}

\begin{abstract}
Reasoning and tool outputs can occupy over two-thirds of a coding agent's context. Long-horizon agents repeatedly pause for tool calls and resume with growing histories. Even while an agent waits, its key--value cache can occupy GPU memory needed by others. Evicting entries can make a request cheaper, yet the agent may spend the savings on extra requests to recover lost information.
We present \sys{}, a learned KV eviction policy integrated into SGLang for long-horizon agents. The controller encodes each complete group of keys and values once, then ranks surviving groups under a hard retention budget. The integration preserves logical token positions while freeing physical slots for other requests.
On fixed coding trajectories, our base controller retained less tool output than R-KV but kept more paths and identifiers intact until reuse. On SWE-Bench Pro V2, our base and recurrent controllers evicted about 58\% of KV positions while matching our runtime without eviction at about 92\% pass rate. Across SWE-Bench Pro V2 and all four LOCA-bench settings, our base controller alone outperformed all four eviction baselines in pass rate, turns, tool calls, and cumulative input tokens. On the SWE-Bench Pro V2 Hard split, our base controller delivered over $2.2\times$ as many verified solutions per hour as unmodified SGLang without eviction.
\end{abstract}

\input{sections/01_introduction}

\input{sections/02_motivation}
\input{sections/03_controller}
\input{sections/04_system}
\input{sections/05_setup}
\input{sections/06_evaluation}

\input{sections/07_serving}
\input{sections/07_related_work}
\input{sections/08_conclusion}

\section*{Impact Statement}
This paper presents work whose goal is to advance the field of machine learning. There are many potential societal consequences of our work, none of which we feel must be specifically highlighted here.

\bibliography{references}
\bibliographystyle{icml2027}

\newpage
\appendix
\onecolumn
\raggedbottom
\input{sections/09_appendix}
\input{sections/10_mechanism_tests}
\input{sections/11_hard51_timing}

\end{document}

%% file: sections/01_introduction.tex
\section{Introduction}\label{sec:intro}

\begin{figure*}[t]
\centering
\includegraphics[width=0.92\textwidth]{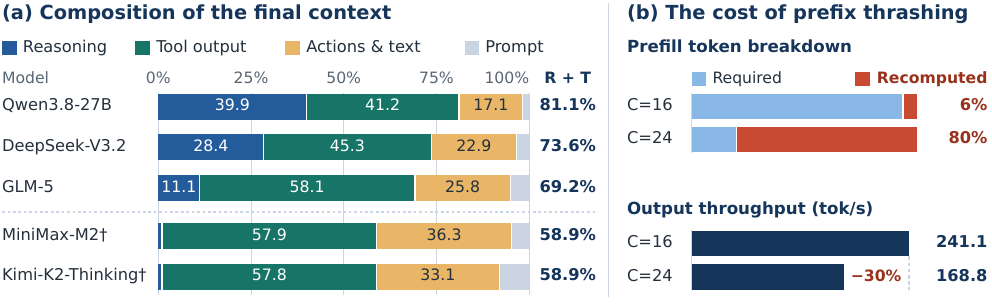}
\caption{\textbf{Agent histories and prefix thrashing.} \textbf{(a)} Final context shares on coding tasks (R+T: reasoning plus tool output; $\dagger$: prior reasoning dropped each turn; Appendix~\ref{app:tokens}). \textbf{(b)} Unmodified SGLang (43\,GiB/GPU) replaying 24-turn traces across $C$ concurrent sessions without prefix sharing.}
\label{fig:motivation}
\end{figure*}

A coding agent may inspect dozens of files, try several patches, and run tests before submitting a fix. Each step adds reasoning or tool output that later requests can reuse. Across the five models in Figure~\ref{fig:motivation}a, tool outputs alone occupy 41--58\% of the final context. For the three models evaluated with prior reasoning retained, reasoning and tool outputs together account for 69--81\%.

Architectural compression~\citep{ainslie2023gqa,deepseekv2_2024,yang2024gateddeltanet,deepseekv41flash_2026} and quantization~\citep{kivi2024} reduce the bytes needed per token. Each full-attention layer still appends a key and value for every token, so the key--value cache continues to grow. While an agent waits for a tool, keeping its prefix resident occupies GPU memory. If the server displaces that prefix to make room for another agent, it must rebuild the missing entries when the first agent returns. In Figure~\ref{fig:motivation}b, increasing concurrency from 16 to 24 sessions raises the share of recomputed prefill tokens from 6\% to 80\%, while output throughput falls by 30\%.

Proactive key--value eviction, or KV eviction, can keep more prefixes resident by removing selected entries from each. Unlike editing the context, eviction changes which past positions the model can attend to without changing the context already produced. An agent that loses access to a useful detail may spend extra turns recovering it or proceed with an error. Prior work has observed longer trajectories and repeated inspections under agent context management~\citep{lindenbauer2025complexity,hong2026contextureruntimecontexteviction} and online KV compaction, including cases where heuristic eviction sharply increases turns at nearly unchanged accuracy~\citep{liu2026onlinecompaction}.

The practical risk is that \emph{extra interactions can offset the savings from a smaller cache}. Every extra turn and tool call adds latency and lengthens subsequent prompts. In Section~\ref{sec:eval}, we observe the same hidden cost on SWE-Bench Pro V2: simple eviction policies can match in both eviction rate and pass rate while differing by about 25\% in tool calls and over $1.6\times$ in cumulative input tokens. Pass rate alone hides this difference in workload.

Because an observation that draws little attention now may become essential several turns later, effective eviction should judge future utility rather than only current attention~\citep{cai2025rkv,huang2026commitkv,moschella2026kvp,gu2026gating}. We present \sys{}, a learned KV eviction policy integrated into SGLang, and evaluate whether its released capacity yields more verified solutions per hour after accounting for changes in agent behavior.

\textbf{Contributions.} \textbf{(1) Learned cross-turn retention.} A controller that encodes each complete KV group once and re-ranks survivors across turns, trained under hard eviction so it observes the downstream effect of each drop. \textbf{(2) Reusable sparse capacity.} An SGLang integration supporting KV eviction with fixed logical positions and radix prefix reuse, asynchronously reclaiming physical slots and sharing GPU memory between KV and recurrent states. \textbf{(3) Closed-loop evaluation.} Across fixed-trajectory diagnostics, coding and multi-application benchmarks, and timed serving batches, \sys{} preserves reused details far better than heuristic baselines, avoids the extra interactions that erode cache savings, and converts released capacity into higher verified task throughput.

%% file: sections/02_motivation.tex
\section{Problem Formulation}\label{sec:problem}

Let $H_t$ be the logical history of $L_t$ tokens at decision $t$, including the prompt, reasoning, actions, and observations. With $L_{\rm FA}$ full-attention layers, $H_{\rm kv}$ KV heads of width $d_h$, and $s$ bytes per element, attention stores $b_{\rm tok}=2L_{\rm FA}H_{\rm kv}\,d_h\,s$ bytes per token. A hybrid model also holds $b_{\rm rec}$ bytes of recurrent state per session.

Attention sees $M_t=|V_t|$ positions in $V_t\subseteq\{0,\ldots,L_t-1\}$. Among groups $\mathcal I_g=\{8g,\ldots,8g+7\}$, only complete live groups outside the protected prompt prefix and recent suffix belong to the eligible set $\mathcal E_t$. An incomplete tail stays visible. Evicting $\mathcal D_t\subseteq\mathcal E_t$ changes visibility to $V'_t=V_t\setminus\bigcup_{g\in\mathcal D_t}\mathcal I_g$ but leaves $H_t$ and the existing recurrent state intact. The next token still occupies position $L_t$.

\textbf{Closed-loop objective.}
Although eviction leaves $H_t$ unchanged, it can alter the agent's subsequent actions. Extra turns and longer prompts can offset the gains from higher concurrency.
Our goal is to solve more tasks per hour under a fixed GPU memory budget while maintaining task success rates.

%% file: sections/03_controller.tex
\begin{figure*}[t]
\centering
\includegraphics[width=0.90\textwidth]{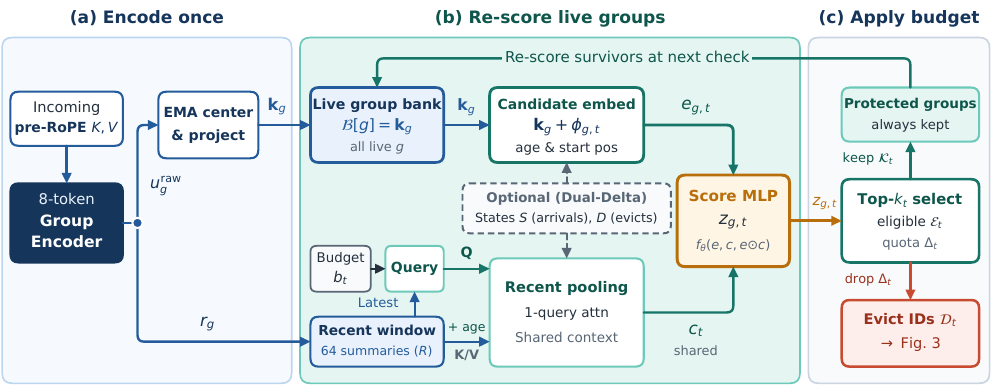}
\caption{\textbf{\sys{} controller overview.} Blue boxes denote persistent states ($\mathcal B$, $R$); solid paths show \kvbase{} encoding each complete group once and re-scoring live groups at each check; dashed paths mark optional \kvdual{} states $S, D$ (Appendix~\ref{app:delta}).}
\label{fig:controller_arch}
\end{figure*}

\section{Learning KV Retention under Hard Budgets}\label{sec:controller}

Appending tokens to a cached prefix leaves its keys and values unchanged, while their usefulness changes across turns: a failure trace guides the next edit and matters less once tests pass. Our base controller, \kvbase{}, therefore encodes each complete group once and re-ranks survivors as context evolves (Figure~\ref{fig:controller_arch}, Algorithm~\ref{alg:retention}).

\subsection{Controller Architecture and State}

\textbf{One-time group encoding.}
Each complete eight-token group $g$ is encoded once into two vectors (Figure~\ref{fig:controller_arch}a): an \emph{index vector} $\mathbf{k}_g$ in the live bank $\mathcal B$, and a \emph{local summary} $r_g$ in the recent window $R$. Across full-attention layers, it normalizes pre-RoPE keys and unquantized values, projects their concatenation, and combines layer projections. A bidirectional \texttt{GroupEncoder} attends over the eight token features to output raw content $u_g^{\rm raw}$ and $r_g$. Before projecting $u_g^{\rm raw}$ to $\mathbf{k}_g$, subtracting an exponential moving average of strictly earlier content attenuates repeated boilerplate such as tool formatting.

\textbf{Decoupled state lifetimes.}
$\mathcal B$ holds $\mathbf{k}_g$ for every live group regardless of age, whereas $R$ is a 64-slot FIFO window of the newest summaries regardless of eviction. Evicting a group removes $\mathbf{k}_g$ from $\mathcal B$ without erasing $r_g$ from $R$, while displacing an older summary from $R$ leaves its $\mathbf{k}_g$ in $\mathcal B$ for continued scoring.

\textbf{Parallel candidate scoring.}
At check $t$, the scorer combines two paths (Figure~\ref{fig:controller_arch}b). For shared context $c_t$, a query combines a learned seed, the newest summary in check-time window $\widehat R_t$ (Section~\ref{subsec:checks}), and budget state $b_t$, attends over $\widehat R_t$ with capped log-age embeddings, and applies a residual FFN with layer normalization. In parallel, because pre-RoPE keys keep $\mathbf{k}_g$ turn-invariant, bounded features $\phi_{g,t}$ inject capped log age and exponentially decaying start proximity without rescanning backbone KV tensors:
\begin{equation}\label{eq:retention_score}
\begin{aligned}
    e_{g,t} &= \operatorname{LN}(W_k\mathbf{k}_g + W_p\phi_{g,t}), \\
    z_{g,t} &= f_\theta([e_{g,t}; c_t; e_{g,t}\odot c_t]).
\end{aligned}
\end{equation}
The elementwise product lets $c_t$ modulate candidate features; confining attention to 64 recent slots keeps scoring linear in $|\mathcal E_t|$.

\textbf{Optional recurrent states.}
Once a group leaves both $\mathcal B$ and $R$, \kvbase{} keeps no record of it. \kvdual{} adds fixed-size arrival state $S$ and confirmed-eviction state $D$ augmenting $e_{g,t}$ and $c_t$ without changing eligibility or quotas (dashed paths in Figure~\ref{fig:controller_arch}; Appendix~\ref{app:delta}).

\subsection{Hard Budgets and Online Checks}\label{subsec:checks}

\textbf{Round-dependent hard budget.}
At check $t$, with $P_t$ protected prompt-prefix and recent-suffix positions rounded to group boundaries and $n_t$ tool rounds, the target live length is $T_t = P_t + \rho(n_t)(L_t - P_t)$, where
\begin{equation}\label{eq:budget}
    \rho(n_t) = \rho_{\min} + (\rho_0 - \rho_{\min}) e^{-n_t/\tau_r}
\end{equation}
tightens from $\rho_0$ toward floor $\rho_{\min}$ with decay $\tau_r$. Quota $\Delta_t$ counts complete groups above $T_t$ capped by $|\mathcal E_t|$, leaving $k_t = |\mathcal E_t| - \Delta_t$ eligible groups to keep and budget vector $b_t=(M_t,T_t,M_t-T_t)/L_t$. Protected groups and top-$k_t$ eligible groups survive; the remaining $\Delta_t$ form $\mathcal D_t$ (Figure~\ref{fig:controller_arch}c). Since $\rho_{\min}$ applies only to $L_t - P_t$, realized eviction can stay below $1-\rho_{\min}$.

\textbf{Training versus serving check boundaries.}
Training checks run every 512 tokens on group boundaries ($\widehat R_t{=}R$). Serving checks trigger during decode after $\ge 512$ new tokens and may land mid-group after arbitrary-length tool outputs (1--7 trailing tokens). \texttt{GroupEncoder} then masks missing positions into a temporary summary $r_{\rm tail}$ to form $\widehat R_t{=}\textsc{Last}_{64}(R\Vert r_{\rm tail})$ (Algorithm~\ref{alg:retention}), leaving $R$, $\mathcal B$, and the EMA unchanged until all eight tokens arrive.

\begin{algorithm}[t]
\caption{Shared KV retention rule}\label{alg:retention}
\small
\begin{algorithmic}[1]
\STATE \textbf{On arrival of complete group $g$ in order:}
\STATE $(u_g^{\mathrm{raw}}, r_g) \gets \textsc{GroupEncoder}(\mathrm{features}_g)$
\STATE $u_g \gets u_g^{\mathrm{raw}}-\mu_{<g}$; update EMA with $u_g^{\mathrm{raw}}$
\STATE $\mathcal B[g]\gets\textsc{Index}(u_g)$; $R\gets\textsc{Last}_{64}(R\Vert r_g)$
\STATE \textbf{At a check $t$:}
\STATE $\mathcal E_t\gets\operatorname{IDs}(\mathcal B)\setminus\{\text{protected group IDs}\}$
\STATE $T_t\gets P_t+\rho(n_t)(L_t-P_t)$
\STATE $\Delta_t\gets\min(|\mathcal E_t|,\max(0,\lfloor(M_t-T_t)/8\rfloor))$
\STATE $k_t\gets |\mathcal E_t|-\Delta_t$; $b_t\gets(M_t,T_t,M_t-T_t)/L_t$
\STATE $\widehat R_t\gets R$; \textbf{if} tail is incomplete \textbf{then} $\widehat R_t\gets\textsc{Last}_{64}(R\Vert\textsc{MaskedSummary}(\mathrm{tail}))$
\STATE $c_t\gets\textsc{ReadRecent}(\widehat R_t,b_t)$
\STATE \textbf{Parallel $\forall g{\in}\mathcal E_t$:} $z_{g,t}{\gets}\textsc{Score}(\textsc{Embed}(\mathcal B[g],\phi_{g,t}),c_t)$
\STATE $\mathcal K_t\gets \operatorname{TopK}_{g\in\mathcal E_t}(z_{g,t}, k_t)$; propose $\mathcal D_t=\mathcal E_t\setminus\mathcal K_t$
\STATE \textbf{On confirmation:} retire committed IDs from $\mathcal B$
\end{algorithmic}
\end{algorithm}

\subsection{Distillation under Hard Eviction Budgets}

We train the controller and arrival projections to match the frozen full-KV teacher at later assistant targets $i\in\mathcal T$ via forward KL divergence,
\begin{equation}\label{eq:kl_loss}
    \mathcal L_{\mathrm{KL}} = \frac{1}{|\mathcal T|}\sum_{i\in\mathcal T} D_{\mathrm{KL}}(p_i^{\mathrm{full}}\|p_i^{\mathrm{sparse}}),
\end{equation}
without group-importance labels, task verdicts, or tool counts.

Training applies the same hard top-$k_t$ selection $q_g^{\mathrm{hard}}\in\{0,1\}$ as inference so later tokens face genuine eviction. All eight tokens in group $g$ share a straight-through gate $m_g$ multiplying their unnormalized attention weights, with $m_\tau{=}1$ on protected tokens:
\begin{equation}\label{eq:st_and_zero_grad}
\begin{aligned}
    m_g &= q_g^{\mathrm{hard}} + q_g^{\mathrm{soft}} - \mathrm{sg}(q_g^{\mathrm{soft}}), \\
    O_i &= \frac{1}{Z_i}\sum_{\tau\le i} m_\tau e^{\ell_{i\tau}} v_\tau,\quad Z_i = \sum_{\tau\le i} m_\tau e^{\ell_{i\tau}}, \\
    \left.\frac{\partial O_i}{\partial m_g}\right|_{m_g=0}
    &= \sum_{\tau\in\mathcal I_g}\frac{e^{\ell_{i\tau}}}{Z_i}(v_\tau - O_i),
\end{aligned}
\end{equation}
where $\mathrm{sg}$ stops gradients, $\ell_{i\tau}$ is an attention logit, and $v_\tau$ a value vector. Because $m_g$ enters multiplicatively rather than via additive $-\infty$ masking, evicted groups contribute zero to $O_i$ yet receive a non-zero counterfactual gradient for restoring them. Within a segment, evicted groups stay masked forward yet keep their KV for this gradient; across truncated segments, only surviving sparse KV and controller state carry over.

For $0 < k_t < |\mathcal E_t|$, we standardize $z_{g,t}$ over $\mathcal E_t$ to $\hat z_{g,t}$ and solve for $\vartheta_t$ so soft gates $q_g^{\mathrm{soft}} = \sigma((\hat z_{g,t} - \vartheta_t)/T_{\mathrm{soft}})$ sum to $k_t$; endpoint cases fix gates to 0 or 1, and inference uses hard selection only. Appendices~\ref{app:training} and~\ref{app:instantiation} list hyperparameters and schedules.

%% file: sections/04_system.tex
\section{Turning Eviction into Reusable Capacity}\label{sec:system}

\begin{figure*}[t]
\centering
\includegraphics[width=0.90\textwidth]{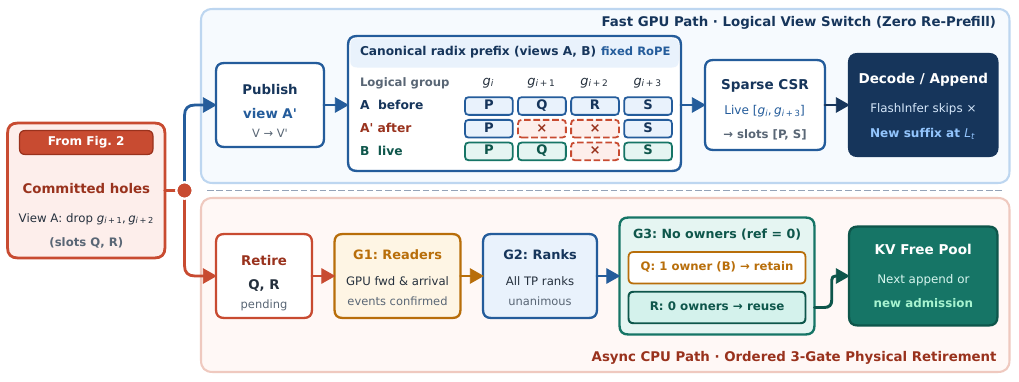}
\caption{\textbf{Sparse continuation and asynchronous slot reclamation.} Top: the GPU switches view $A{\to}A'$ over live indices at fixed rotary positions. Bottom: the host reclaims retired slots only after all three gates pass (slot $R$ returns to the free pool while view $B$ retains $Q$).}
\label{fig:system_arch}
\end{figure*}

Eviction saves computation as soon as attention stops reading a group, but it makes room for other sessions only when the server can reuse the slots. Figure~\ref{fig:system_arch} shows how our SGLang integration~\citep{zheng2024sglang} separates these events.

\subsection{Position-Preserving Sparse Continuation}\label{subsec:sparse_cont}

While an agent waits for a tool, the server parks its session but keeps the original token sequence $H_t$ in the radix tree. If the prefix remains resident, the server matches all $L_t$ logical positions on return, including holes, so only the new suffix needs prefill. Separate visibility masks let sessions sharing a prefix retain different groups, while the runtime counts references to shared slots.

On eviction, the planner packs the surviving indices into paged sparse attention buffers without moving KV tensors or changing their rotary positions. Attention kernels then skip holes across layers, heads, and tensor-parallel ranks. Serving measurements include any recomputation needed to restore displaced sessions.

\subsection{Physical Slot Reclamation and Elastic Allocation}\label{subsec:async_reclaim}\label{subsec:elastic_pool}

The decode path publishes the new view immediately, while the host queues retired slots for reclamation. Before returning a slot, the host waits for all prior GPU readers to finish, including those extracting arrival features. It then checks that all tensor-parallel ranks agree on retirement and that no active or parked session still owns the slot.

In a hybrid model each session also needs recurrent state equivalent to $b_{\rm rec}/b_{\rm tok}$ KV slots. A static partition can exhaust recurrent slots while KV space sits idle, or reserve too many and displace useful prefixes. Building on SGLang's elastic allocation~\citep{sglangteam2025hybrid}, we keep virtual addresses fixed and reassign physical pages between the two pools at safe scheduling boundaries. A free slot can serve a new request even if other slots on its page remain live. Only fully unused pages can change pools. Appendix~\ref{app:vmm} illustrates the allocation.

%% file: sections/05_setup.tex
\section{Task Performance and Interaction Cost}\label{sec:setup}\label{sec:eval}

\newcommand{\taskmetrics}{\multicolumn{2}{c}{Rates (\%)} & \multicolumn{4}{c}{Mean per task}}
\newcommand{\taskcolumns}{Evict & Pass & Turns & Tool calls & Total Input & Output}
\begin{table}[t]
\centering
\caption{\textbf{SWE-Bench Pro V2.} Means over all 642 tasks. Bold marks the best pass rate and costs among eviction policies.}
\label{tab:main_results}
{\footnotesize
\setlength{\tabcolsep}{0pt}
\begin{tabular*}{\columnwidth}{@{\extracolsep{\fill}}l *{6}{r}@{}}
\toprule
\multirow{2}{*}{Method} & \taskmetrics \\
\cmidrule(lr){2-3}\cmidrule(lr){4-7}
 & \taskcolumns \\
\midrule
Default & 0.0 & 91.6 & 51.0 & 68.5 & 2.60M & 35.59k \\
Elastic & 0.0 & 92.1 & 50.4 & 67.8 & 2.57M & 34.87k \\
\midrule
Random & 58.3 & 90.3 & 60.8 & 79.6 & 4.36M & 49.76k \\
R-KV & 57.9 & 90.3 & 76.7 & 98.6 & 6.28M & 56.49k \\
CommitKV & 48.3 & 91.7 & 72.6 & 95.2 & 5.60M & 52.99k \\
Sink+Recent & 58.2 & 90.3 & 62.3 & 79.1 & 3.85M & \textbf{36.81k} \\
\textbf{Base} & 58.2 & 91.9 & 53.4 & 65.1 & 3.09M & 38.78k \\
\textbf{Dual-Delta} & 58.0 & \textbf{92.1} & \textbf{53.1} & \textbf{64.7} & \textbf{2.98M} & 38.22k \\
\bottomrule
\end{tabular*}}
\end{table}

\begin{table*}[!t]
\centering
\caption{\textbf{LOCA-bench (75 tasks per scale).} Metrics follow Table~\ref{tab:main_results}; bold marks the best eviction result per scale and floor (scoring in Appendix~\ref{app:loca}).}
\label{tab:loca}
{\footnotesize
\setlength{\tabcolsep}{0pt}
\begin{tabular*}{\textwidth}{@{\extracolsep{\fill}}c l *{6}{r}@{\hspace{1.6em}}*{6}{r}@{}}
\toprule
 & & \multicolumn{6}{c}{\textbf{16K environments}} & \multicolumn{6}{c}{\textbf{32K environments}} \\
\cmidrule(lr){3-8}\cmidrule(lr){9-14}
\multirow{2}{*}{$\rho_{\min}$} & \multirow{2}{*}{Method} & \taskmetrics & \taskmetrics \\
\cmidrule(lr){3-4}\cmidrule(lr){5-8}\cmidrule(lr){9-10}\cmidrule(lr){11-14}
 & & \taskcolumns & \taskcolumns \\
\midrule
\multirow{2}{*}{---} & Default & 0.0 & 93.3 & 15.6 & 35.8 & 0.76M & 20.06k & 0.0 & 92.0 & 16.3 & 42.0 & 0.97M & 26.64k \\
 & Elastic & 0.0 & 93.3 & 16.6 & 36.8 & 0.86M & 21.45k & 0.0 & 88.0 & 17.9 & 40.7 & 1.13M & 31.41k \\
\midrule
\multirow{6}{*}{0.4} & Random & 47.8 & 45.3 & 23.3 & 57.3 & 1.33M & 38.32k & 47.2 & 30.7 & 27.8 & 74.8 & 2.45M & 54.71k \\
 & R-KV & 45.0 & 82.7 & 22.4 & 48.8 & 1.26M & 30.17k & 46.6 & 65.3 & 25.9 & 64.6 & 2.12M & 43.31k \\
 & CommitKV & 20.9 & 74.7 & 21.7 & 43.9 & 1.08M & 26.76k & 17.3 & 73.3 & 26.8 & 60.0 & 1.89M & 42.66k \\
 & Sink+Recent & 47.8 & 77.3 & 24.7 & 52.4 & 1.43M & 30.14k & 49.7 & 62.7 & 25.8 & 64.0 & 1.95M & 40.54k \\
 & \textbf{Base} & 44.2 & \textbf{85.3} & \textbf{18.1} & \textbf{38.5} & \textbf{0.94M} & \textbf{26.24k} & 47.6 & 81.3 & 22.3 & 52.4 & 1.66M & 39.49k \\
 & \textbf{Dual-Delta} & 43.8 & 82.7 & 19.0 & 42.5 & 1.00M & 27.02k & 48.2 & \textbf{82.7} & \textbf{21.9} & \textbf{48.1} & \textbf{1.40M} & \textbf{37.70k} \\
\midrule
\multirow{6}{*}{0.6} & Random & 31.0 & 56.0 & 21.7 & 51.3 & 1.33M & 36.04k & 31.5 & 54.7 & 24.9 & 64.1 & 2.03M & 49.69k \\
 & R-KV & 28.9 & 81.3 & 18.3 & 41.3 & 0.82M & 24.39k & 30.5 & 77.3 & 20.3 & 48.4 & 1.42M & 37.22k \\
 & CommitKV & 18.7 & 78.7 & 22.5 & 45.7 & 1.24M & 28.90k & 15.3 & 72.0 & 25.7 & 53.7 & 1.90M & 38.57k \\
 & Sink+Recent & 30.6 & 78.7 & 18.8 & 40.0 & 0.82M & \textbf{22.19k} & 33.0 & 74.7 & 21.8 & 52.6 & 1.34M & \textbf{31.69k} \\
 & \textbf{Base} & 29.9 & 88.0 & 17.1 & 35.9 & 0.77M & 22.97k & 31.6 & \textbf{90.7} & \textbf{18.1} & \textbf{45.3} & \textbf{1.11M} & 32.68k \\
 & \textbf{Dual-Delta} & 28.7 & \textbf{90.7} & \textbf{16.4} & \textbf{35.5} & \textbf{0.71M} & 22.78k & 31.4 & 88.0 & 19.5 & 46.0 & 1.34M & 34.24k \\
\bottomrule
\end{tabular*}}
\end{table*}

\subsection{Experimental Setup}

Two 48\,GiB GPUs serve Qwen3.8-27B in FP8~\citep{qwen2026fp8card,qwen38_2026} with FP8 KV and FP32 Gated DeltaNet (GDN) states. On \href{https://github.com/scaleapi/SWE-bench_Pro-os/tree/66f92766bba642462d4bbe5479e83f91f9211862}{SWE-Bench Pro V2}~\citep{deng2025swebenchpro,dan2026swebenchprov2}, we grade patches for all 642 tasks in fresh containers. On LOCA-bench~\citep{locabench}, a ReAct agent works across applications; we evaluate at 16K and 32K to limit history truncation, which otherwise obscures KV eviction.

\textbf{Controllers.}
We initialize shared weights identically and train Base and Dual-Delta on the same 5,200 benchmark-disjoint trajectories in the same order, with matching eviction budgets. Agent and serving runs use the final step~2050 weights; fixed-trajectory diagnostics (Section~\ref{sec:mechanism}) use step~1700 from the same runs, already within 2\% of step~2050 in Dev80 KL (Table~\ref{tab:kl_ablation}; Appendix~\ref{app:training}).

\textbf{Baselines.}
Default \fullkv{} runs unmodified SGLang~v0.5.18, whereas Elastic \fullkv{} disables eviction within our runtime so quality comparisons isolate eviction from runtime differences (Tables~\ref{tab:main_results} and~\ref{tab:loca}; Appendix~\ref{app:instantiation}). Random samples eligible groups uniformly, Sink+Recent evicts the oldest, and R-KV ranks groups by their maximum token score~\citep{cai2025rkv}. The default floor is 0.4.

We reimplement CommitKV~\citep{huang2026commitkv} on the shared 512-token schedule, scoring up to 64 recent 16-token pages per turn and supplementing joint evictions with the lowest-impact scored pages; after long tool outputs, this bounded window can leave part of the quota unfilled (Tables~\ref{tab:main_results} and~\ref{tab:loca}).

\begin{figure*}[t]
\centering
\includegraphics[width=0.92\textwidth]{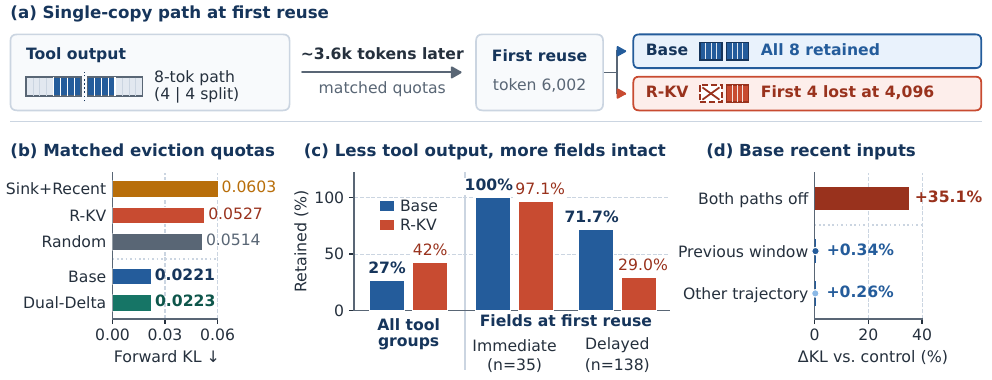}
\caption{\textbf{Retention on fixed trajectories (step~1700).} \textbf{(a)} Example single-copy file path spanning two 8-token groups. \textbf{(b)} Forward KL per assistant token over 80 trajectories under matched quotas. \textbf{(c)} Tool-group survival vs.~intact fields at first reuse on 32 coding trajectories. \textbf{(d)} Relative KL change under Base recent-window interventions.}
\label{fig:mechanism}
\end{figure*}

\textbf{Metrics.}
Alongside pass rate and mean eviction fraction, we report four per-task means: \emph{Turns} (generation requests), \emph{Tool calls} (executed invocations; multiple per turn allowed), \emph{Total Input} ($\sum_{j=1}^T L_j^{\rm prompt}$, including cached prefixes), and \emph{Output} (generated tokens).

\subsection{Task Success under KV Eviction}\label{subsec:quality}

With about 58\% eviction on SWE-Bench Pro V2, Base solves 590 of 642 tasks and Dual-Delta solves 591 (Table~\ref{tab:main_results}). Elastic \fullkv{} also solves 591. Dual-Delta and Elastic share 560 solved tasks and each solves 31 unique tasks.

On LOCA-bench (Table~\ref{tab:loca}), Base alone outperforms all four eviction baselines in pass rate, turns, tool calls, and total input across all four settings, while Dual-Delta improves further in two of them. Elastic \fullkv{} solves four to eight more tasks at the default floor.

\subsection{Interaction Cost beyond Task Success}\label{subsec:loca}

At roughly 58\% eviction on SWE-Bench Pro V2, Random, R-KV and Sink+Recent each solve 90.3\% of tasks, yet average 79--99 tool calls and 3.85M--6.28M input tokens per task (Table~\ref{tab:main_results}). Compared with Sink+Recent, the lowest-input eviction baseline, Base and Dual-Delta use 20\% and 23\% less input and make 18\% fewer tool calls, though they generate slightly more output. Relative to Elastic \fullkv{}, both make 4\% fewer tool calls with 16--20\% more input (length breakdown in Appendix~\ref{app:per_round}).

On LOCA-bench, both controllers take fewer turns and make fewer tool calls than all four eviction baselines. At 32K and $\rho_{\min}{=}0.6$, Dual-Delta and Sink+Recent average 1.34M input tokens per task but solve 66 and 56 tasks, respectively. Base solves 68 with 1.11M input tokens per task.

\textbf{Sensitivity to retention budgets.}
Raising $\rho_{\min}$ to 0.6 on LOCA-bench lowers the controllers' eviction rates to 29--32\%. Both solve two to seven more tasks with fewer tool calls. At 32K, Dual-Delta matches Elastic \fullkv{} and Base solves two more tasks.

%% file: sections/06_evaluation.tex
\section{Understanding Learned KV Retention}\label{sec:mechanism}

In closed-loop evaluation, different eviction policies can lead agents to inspect different files and take different actions. To compare what each policy retains from the same history, we replay 48 multi-domain and 32 coding trajectories, fixing the token sequences and matching eviction counts at every check. Against R-KV, which combines recent attention with key redundancy, both Base and Dual-Delta reduce forward KL from \fullkv{} by about 58\% and improve on 73 of 80 trajectories each (Figure~\ref{fig:mechanism}b).
\begin{figure*}[t]
\centering
\includegraphics[width=0.90\textwidth]{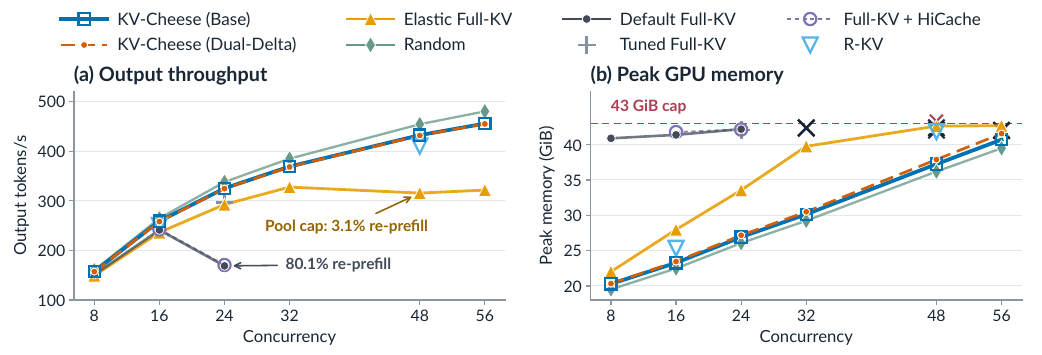}
\caption{\textbf{Fixed 24-turn replay.} Re-prefill is the share of prefill tokens spent rebuilding prefixes. Crosses mark incomplete runs. Default and HiCache time out after one hour at $C{=}32,48,56$. Tuned times out at $C{=}32$ and exceeds 43\,GiB at $C{=}48$.}
\label{fig:scalability}
\end{figure*}

\subsection{Preserving Evidence across Interactions}\label{subsec:reuse}

Figure~\ref{fig:mechanism}a shows a single-copy 8-token file path from one of the 32 coding trajectories, split 4+4 across two adjacent KV groups. After an intervening turn and roughly 3,600 tokens under matched quotas, the assistant repeats the path verbatim at token~6,002. By then, R-KV has evicted the first group at token~4,096, whereas Base keeps both groups live while retaining only 27\% of eligible tool-output groups overall versus 42\% for R-KV (Figure~\ref{fig:mechanism}c, left).

Earlier reasoning can guide an edit without verbatim repetition. File paths and code identifiers from tools (\emph{fields}), by contrast, let us trace verbatim reuse unambiguously. To avoid ambiguity from repeated mentions across tool calls, we track fields introduced by a single tool output that face at least one eviction check before first verbatim reuse (173 fields across the 32 coding trajectories). Just before each field's first reuse, we check whether at least one copy in the original tool output still has all of its KV groups live.

We split these 173 fields by reuse timing (Figure~\ref{fig:mechanism}c, right). For the 35 \emph{immediate} reuses in the next reply, both policies keep nearly all intact: 100\% (35/35) for Base and 97.1\% (34/35) for R-KV. For the 138 \emph{delayed} reuses separated by at least one intervening reply, Base keeps 71.7\% (99/138) intact versus 29.0\% (40/138) for R-KV (overall: 77.5\% vs.~42.8\%).

To rule out that Base merely favors certain tool outputs or early lines, we pair 93 of the 138 delayed reuses with a nearby non-overlapping text span in the same output, matching token length and 8-token group alignment so both cover equally many groups. On these 93 pairs, Base keeps 74.2\% of fields versus 61.3\% of matched neighbors ($+12.9$ points), whereas R-KV keeps 37.6\% versus 41.9\% ($-4.3$ points), yielding a 17.2-point net selectivity gain for fields over surrounding text (Appendix~\ref{app:reuse}).

\textbf{Repeated inspection.}
We return to closed-loop evaluation to examine whether agents repeatedly retrieve the same information. On SWE-Bench Pro V2, we count exact repeats of a read command and its output after at least ten intervening tool actions. Per 1,000 eligible reads, Base and Dual-Delta incur 5.8 and 7.6 delayed repeats, compared to 9.8--28.3 for the eviction baselines and zero for \fullkv{} (Appendix~\ref{app:rereads}).

\subsection{Signals Guiding Retention Decisions}\label{subsec:signals}\label{subsec:ablation}

To identify which inputs drive these retention decisions, we run targeted interventions on frozen step~1700 checkpoints that separate recent context from each historical group's own features.

\textbf{Recent context.}
Disabling both recent inputs to Base (the latest summary in the query and cross-attention over recent groups) raises forward KL by 35\% on the 80 trajectories. Replacing the current window with the preceding one or one from another trajectory matched by domain and stage raises KL by only 0.34\% and 0.26\%, respectively (Figure~\ref{fig:mechanism}d). The controller therefore relies on the presence and coarse scale of the recent window rather than fine-grained matching against the current turn's content.

\textbf{Historical group features.}
Disabling both recent inputs and fixing the budget vector to its training mean leaves only each historical group's encoding and position, yet Base still retains 74\% of its KL advantage over R-KV at unchanged quotas and keeps 135/173 reused fields intact (matching full Base's 134/173). Reusable fields thus depend primarily on historical group features, while the accompanying one-third KL increase shows that recent context protects broader predictive signals beyond literal fields (Appendix~\ref{app:interventions}).

\textbf{Recurrent states.}
In Dual-Delta, masking the trained readouts of the arrival state $S$, the eviction state $D$, or both at step~1700 raises KL by 2.43\%, 0.55\%, and 2.54\%, respectively. Across matched training runs, the two controllers remain close: Base leads slightly at steps~1650 and~1700, while Dual-Delta achieves 2.26\% lower KL at step~2050 (Appendix~\ref{app:interventions}).

%% file: sections/07_serving.tex
\section{Serving Performance}\label{sec:serving}

\subsection{Throughput under Fixed Workloads}\label{subsec:scalability}

We replay 24 turns of eight Default \fullkv{} traces from the 51-task SWE-Bench Pro V2 Hard split (Hard-51), fixing all input and output tokens. Sessions reach 55.2k tokens on average and reuse only their own prefixes. Both serving experiments cap memory at 43\,GiB per GPU.

\textbf{Tuning the static split.}
Tuned \fullkv{} enables SGLang's lazy buffering, caps the GDN pool at $4C$ state slots for $C$ concurrent sessions and gives the remaining cache budget to KV. Replay specifies $C$ in advance. In live traffic, session counts are harder to predict and a fixed split cannot adapt.

Tuning raises throughput at 24 sessions from 169 to 297 output tokens/s (Figure~\ref{fig:scalability}a). At 32, Default, Tuned and HiCache with 20\,GiB of host memory per rank all time out. Elastic \fullkv{} reaches 328 tokens/s. At 48, rebuilding prefixes accounts for 3.1\% of its prefill tokens, as shown in Table~\ref{tab:overhead} (Appendix~\ref{app:system_details}).

\textbf{The cost of selection.}
At 48 sessions, Random and R-KV avoid re-prefill but spend 1.3 and 79.0\,ms per decision, respectively. They deliver 454 and 410 tokens/s, versus 432 for both Base and Dual-Delta. Replay charges for selection but cannot credit a policy for avoiding a later tool call.

\begin{figure*}[t]
\centering
\includegraphics[width=0.92\textwidth]{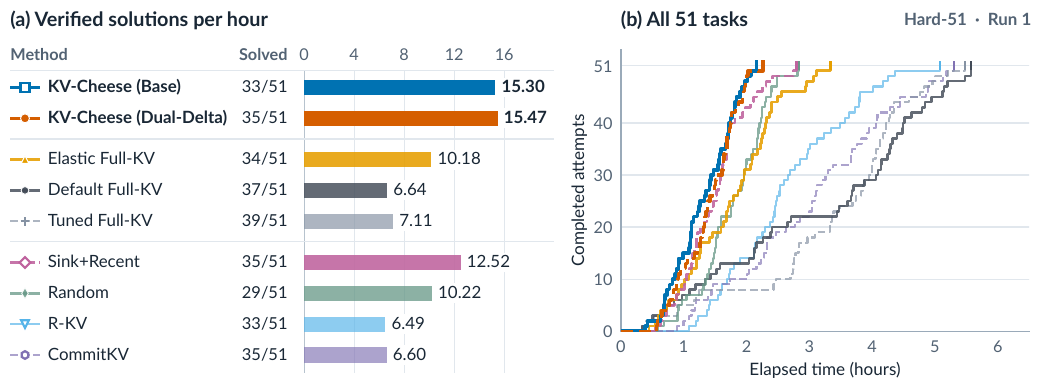}
\caption{\textbf{Hard-51, Run~1.} \textbf{(a)} Verified solutions per hour from first dispatch to last worker exit. \textbf{(b)} Each step counts a completed attempt, whether or not it passed. Figure~\ref{fig:completion_r2} shows Run~2.}
\label{fig:completion}
\end{figure*}

\subsection{End-to-End Agent Throughput}\label{subsec:e2e}

On Hard-51, agents act autonomously and call tools. To evaluate each policy near peak speed under the 43\,GiB/GPU cap, we calibrate its concurrency separately on held-out traces (Appendix~\ref{app:timing}), so policies run at different $C$. We divide verified solutions by elapsed hours from first dispatch to last worker exit, covering inference, tools, and recomputation.

Across two full runs (Figure~\ref{fig:completion}; Table~\ref{tab:hard51_times} and Figure~\ref{fig:completion_r2} in Appendix~\ref{app:timing}), Base leads all non-learned baselines in both runs at 15.30 and 16.05 verified solutions per hour: $2.23$--$2.30\times$ Default \fullkv{}, $1.34$--$1.50\times$ Elastic \fullkv{}, and $1.20$--$1.22\times$ Sink+Recent, the fastest eviction baseline. Dual-Delta matches Base in Run~1 ($1.52\times$ Elastic) and through 45 completions in Run~2, before a single long-running task pulls its Run~2 rate to $0.87\times$ Elastic; a standalone third run solved 40/51 tasks but hit the same tail (11.87 solutions/h; Table~\ref{tab:hard51_times}).

\textbf{Token throughput versus task throughput.} In fixed replay at $C{=}48$ (Section~\ref{subsec:scalability}), Random achieves higher decode throughput than Base (454 vs.~432 tokens/s) due to its negligible selector cost. Yet on Hard-51 at the same calibrated concurrency ($C{=}40$), Base delivers $1.43$--$1.50\times$ as many verified solutions per hour as Random (15.30--16.05 vs.~10.22--11.23). Faster token generation alone does not yield faster task completion when eviction inflates the agent's workload.

%% file: sections/07_related_work.tex
\section{Related Work}\label{sec:related}

\textbf{Agent context and KV compression.}
Transcript edits~\citep{lindenbauer2025complexity,hong2026contextureruntimecontexteviction} and KV compaction~\citep{liu2026onlinecompaction} can alter agent behavior. YOCO, CSA2 and TALA reduce KV storage by sharing cached representations across layers~\citep{sun2024yoco,deepseekv41flash_2026,zheng2026tala}. MiniMax Sparse Attention selects KV blocks for each query~\citep{lai2026msa}. \sys{} instead decides which entries future queries can access.

\textbf{Eviction policies.}
Heuristics use recency, attention, redundancy~\citep{xiao2024streamingllm,zhang2023h2o,li2024snapkv,feng2025adakv,cai2025rkv} or tool-call boundaries~\citep{huang2026commitkv}. AgentKV scores keys with phase-specific queries and compacts KV pages online~\citep{liu2026agentkv}. KVzip and Fast KVzip use context reconstruction~\citep{kim2025kvzip,kim2026fastkvzip}.

IntentKV learns from matches to future tool arguments~\citep{li2026intentkv}. KVP learns per-head policies~\citep{moschella2026kvp}. IndexMem++ distills continuous gates for per-head eviction with separate KV pages~\citep{gu2026gating}. We train \sys{} to match \fullkv{} predictions under hard eviction. All full-attention layers and heads share one decision per eight-token group to fit SGLang's slot layout.

\textbf{Serving systems.}
Runtimes manage pages and shared prefixes~\citep{kwon2023paged,zheng2024sglang,sglangmambacache}, recurrent states~\citep{sglangteam2025hybrid,li2026statetier}, KV lifetimes~\citep{li2026continuum} and sparse blocks~\citep{gao2026vtoken,hao2026sparseengine}. Tangram groups heads by budget for paging~\citep{kim2026tangram}. We measure how eviction affects tool use and verified solutions per hour in long-horizon, closed-loop tasks.

%% file: sections/08_conclusion.tex
\section{Conclusion and Limitations}\label{sec:conclusion}

KV eviction changes how much work an agent generates as well as the cost of serving it. \sys{} learns what to keep across turns and shares freed slots across sessions. Base retains less tool output than R-KV but preserves more paths and identifiers until reuse. Both controllers reduce turns and tool calls relative to four eviction baselines on SWE-Bench Pro V2 and LOCA-bench. Across two Hard-51 runs under the same memory cap, Base delivered $2.23$--$2.30\times$ as many verified solutions per hour as Default \fullkv{} ($1.34$--$1.50\times$ Elastic \fullkv{} and $1.20$--$1.22\times$ the fastest eviction baseline), showing that learned retention turns reclaimed cache capacity into faster task completion.

\textbf{Limitations.}
Compute constraints limited our end-to-end evaluation to one hybrid backbone. We distill the full-KV model's predictions along recorded trajectories that may contain errors. The KL objective rewards matching the teacher even when it favors an incorrect action.

%% file: sections/09_appendix.tex
\section{Cross-Family Context Composition}\label{app:tokens}

Figure~\ref{fig:motivation}a shows our Qwen3.8-27B Hard-51 runs and four SWE-bench Verified models, whereas Table~\ref{tab:token_breakdown} provides extended coverage and counts each token in the final context once. Table~\ref{tab:token_breakdown} covers three sources: our 51 Qwen3.8-27B Hard-51 runs, 1,995 public Open-SWE-Traces trajectories~\citep{ahmad2026openswetraces} (both counted with the Qwen3.8-27B tokenizer), and seven SWE-bench Verified~\citep{jimenez2024swebench,chowdhury2024verified} mini-SWE-agent submissions from the \href{https://github.com/SWE-bench/experiments/tree/40f164d5b8f1d249bf95a6df8b74b577fd8e519d/evaluation/verified}{official submission archive} over a common 32-task subset (each counted with its own tokenizer).

\begin{table}[!ht]
\centering
\caption{\textbf{Final context composition and length.} Percentages weight tokens equally. Median and maximum lengths are in thousands of tokens. The Open-SWE-Traces sample is reported separately from the model rows in Figure~\ref{fig:motivation}a.}
\label{tab:token_breakdown}
\begin{footnotesize}
\setlength{\tabcolsep}{2pt}
\begin{tabular}{@{}lrrrrrrr@{}}
\toprule
\textbf{Source / Model (Interface)} & \textbf{Init.\ (\%)} & \textbf{Think (\%)} & \textbf{Action (\%)} & \textbf{Obs.\ (\%)} & \textbf{Think+Obs (\%)} & \textbf{Median} & \textbf{Max} \\
\midrule
\multicolumn{8}{@{}l}{\textit{Closed-loop Hard-51 runs (interleaved thinking retained)}} \\
Hard-51 $\cdot$ Qwen3.8-27B ($n{=}51$) & 1.74 & 39.87 & 17.15 & 41.24 & \textbf{81.11} & 101.4k & 248.5k \\
\midrule
\multicolumn{8}{@{}l}{\textit{Public dataset aggregate (interleaved thinking retained)}} \\
Open-SWE-Traces v1.2, all ($n{=}1{,}995$) & 2.66 & 36.80 & 15.36 & 45.18 & \textbf{81.98} & 55.8k & 253.9k \\
Open-SWE-Traces v1.2, $\ge$100k ($n{=}373$) & 1.44 & 41.31 & 14.75 & 42.50 & \textbf{83.82} & 127.5k & 253.9k \\
\midrule
\multicolumn{8}{@{}l}{\textit{SWE-bench Verified public submissions by model (native tools, reasoning retained)}} \\
DeepSeek-V3.2 $\cdot$ native tools ($n{=}20$) & 3.49 & 28.36 & 22.89 & 45.26 & \textbf{73.62} & 54.2k & 96.2k \\
GLM-5 $\cdot$ native tools ($n{=}30$) & 5.01 & 11.12 & 25.82 & 58.05 & \textbf{69.18} & 30.8k & 73.4k \\
\midrule
\multicolumn{8}{@{}l}{\textit{SWE-bench Verified public submissions by model (text-command harness, prior \textnormal{\texttt{<think>}} stripped)}} \\
DeepSeek-V3.2 Reasoner $\cdot$ text ($n{=}32$) & 7.47 & 7.63 & 39.25 & 45.65 & \textbf{53.28} & 20.7k & 59.9k \\
GLM-4.6 $\cdot$ text ($n{=}31$) & 7.85 & 0.00 & 41.67 & 50.48 & \textbf{50.48} & 17.7k & 38.6k \\
Kimi-K2-Thinking $\cdot$ text ($n{=}32$) & 8.06 & 1.04 & 33.07 & 57.82 & \textbf{58.86} & 15.2k & 71.7k \\
MiniMax-M2 $\cdot$ text ($n{=}28$) & 4.76 & 0.98 & 36.33 & 57.93 & \textbf{58.91} & 30.4k & 112.7k \\
Qwen3-Coder-480B $\cdot$ text ($n{=}32$) & 7.29 & 0.00 & 38.56 & 54.15 & \textbf{54.15} & 18.5k & 75.3k \\
\bottomrule
\end{tabular}
\end{footnotesize}
\end{table}

\section{Controller Specification, Training, and Implementation}

\subsection{Recurrent Features in the Dual-Delta Variant}\label{app:delta}

Algorithm~\ref{alg:retention} specifies the shared retention rule. The Dual-Delta variant adds two fixed-size controller states updated by gated delta rules~\citep{yang2024gateddeltanet}. Neither state tracks group membership, which is maintained exactly by group ID.

For each newly completed group, we compute address $a_g=\operatorname{unit}(W_a u_g)$ and values $v_g^S=W_v u_g$, $v_g^D=W_d v_g^S$ (omitting affine biases). In arrival order, we set $\bar S_g=\alpha_g S_{g-1}$ and update the observation state once:
\begin{equation}\label{eq:s_update}
 S_g=\bar S_g+\beta_g(v_g^S-\bar S_g a_g)a_g^\top,\qquad
 \alpha_g=\exp[-c_\alpha\sigma(w_\alpha^\top u_g)],\quad \beta_g=\sigma(w_\beta^\top u_g).
\end{equation}
Evicting a group does not undo its contribution to $S$. Instead, the feedback state takes a single batch update over the set $A$ of groups committed for eviction, using each group's cached descriptors before retiring them:
\begin{equation}\label{eq:d_update}
 D_{\mathrm{new}}=D_{\mathrm{old}}+\frac{1}{\max(1,|A|)}\sum_{g\in A}\sigma(w_d^\top u_g)(v_g^D-D_{\mathrm{old}}a_g)a_g^\top.
\end{equation}
A proposal alone never advances $D$. At scoring time, the recent-summary query produces a shared address $a_q$; attention over projections of $S a_q$ and $D a_q$ augments the decision context before its feed-forward block. For each candidate and each state $X\in\{S,D\}$, we also form a relation feature from $P_X v_g^X$ and $P_X(Xa_g-v_g^X)$ via an affine map and SiLU, added before layer normalization in Equation~\eqref{eq:retention_score}. Omitting these updates and readouts leaves bank membership and hard budgets unchanged.

\subsection{Training Protocol and Corpus}\label{app:training}

We freeze Qwen3.8-27B in BF16 and initialize shared parameters, including arrival projections, identically. Both controllers train from scratch with seed~17 on the same ordered stream of 5,200 trajectories (Table~\ref{tab:training_corpus}) and matching per-decision quotas, for 2,050 updates over 277.0M input tokens and 92.0M assistant targets (batch size 16, 16,384-token segments, soft-gate temperature 0.195, learning rate warming up over 30 steps to $2.5{\times}10^{-6}$ and decaying over the final 400 steps to $2.5{\times}10^{-7}$). During corpus construction, we exclude all tasks, repositories, commits, and lexical overlaps matching SWE-Bench Pro V2 (all 642 tasks across 11 repositories) and the Dev80 evaluation trajectories; none of the training sources include LOCA-bench.

On Dev80, we replay 48 multi-domain and 32 SWE trajectories against a BF16 \fullkv{} teacher (49.61\% groups evicted at $\rho_{\min}{=}0.4$).

\begin{table}[!ht]
\caption{\textbf{Training data for both controllers.} Counts refer to unique trajectories.}
\label{tab:training_corpus}
\centering
\small
\begin{tabularx}{0.96\textwidth}{@{}l r X@{}}
\toprule
Domain & Trajectories & Sources \\
\midrule
Coding \& Terminal & 1,800 & \href{https://huggingface.co/datasets/nvidia/Open-SWE-Traces/tree/4fa4c2ae9afc6b397bc50391d43450c79993c138}{OpenCode} (440), OpenHands (520), SWE-agent (560), \href{https://huggingface.co/datasets/allenai/tmax-sft/tree/9d6ab7471ffa2884b2ef0cd2b7e5e22a027ff1b4}{Tmax}/\href{https://huggingface.co/datasets/nvidia/Nemotron-Terminal-Corpus/tree/67a3e039a1b07079c04dcf9d0d03fc5798e24fd9}{Nemotron Terminal} (280) \\
Search \& Retrieval & 1,300 & \href{https://huggingface.co/datasets/zai-org/DeepDive/tree/36b28945eaf271e64003e7fcd4ddb81af0828eb5}{DeepDive} (400), \href{https://huggingface.co/datasets/PolarSeeker/OpenSeeker-v1-Data/tree/5970e581dc1548f37d846a1955cb8b651d2b657e}{OpenSeeker} (900) \\
Tools \& Interactive Envs & 1,300 & \href{https://huggingface.co/datasets/jupyter-agent/jupyter-agent-dataset/tree/10a8dd461bb6c580fa25b83cd3b2f6810f7d6385}{Jupyter}/\href{https://huggingface.co/datasets/FineEnvs/data-agent-sft/tree/6b6b7933a5f3ba8e44625b85d8fe4a50e0bbd518}{FineEnvs} (300), \href{https://huggingface.co/datasets/nvidia/Nemotron-SFT-Agentic-v2/tree/7c804833427f633ccd53b582dbf02525fd680f78}{Nemotron} Interactive (300), Nemotron Tool (300), \href{https://huggingface.co/datasets/Agent-Ark/Toucan-1.5M/tree/0df3cf37f2abefb380370cfb02eabea2a35ae782}{Toucan} (400) \\
Long-Doc Multi-Turn QA & 800 & Constructed ledger (400) and repository-log (400) episodes \\
\bottomrule
\end{tabularx}
\end{table}

\subsection{Backbone Instantiation and Serving Hyperparameters}\label{app:instantiation}

Table~\ref{tab:hyperparameters} summarizes the controller and serving parameters on Qwen3.8-27B. As a zero-eviction consistency check on fixed cold prompts and forced tool calls with 512-token prefill chunks, Elastic \fullkv{} matches Default \fullkv{} logits before sampling; increasing Default's chunk size alone to 4,096 can alter top predictions, consistent with the small opposite-sign variations observed between the two \fullkv{} baselines across benchmarks.

\begin{table}[!ht]
\caption{\textbf{Core controller and serving hyperparameters on Qwen3.8-27B} under 2-way tensor parallelism.}
\label{tab:hyperparameters}
\centering
\small
\begin{tabularx}{0.98\textwidth}{@{}lX@{}}
\toprule
Component & Hyperparameters \\
\midrule
Backbone layers & 16 full-attention layers, indices $\{3,7,\ldots,63\}$; 4 global KV heads, $d_h{=}256$; pre-RoPE BF16 keys and values. \\
Arrival \& \texttt{GroupEncoder} & $d_b{=}128$ per layer (4.19M arrival-projection weights); 8-token groups, 8 heads, FFN width 1024, content width 512, summary width 256 (3.29M encoder weights). \\
Bank \& context & Index width 128; causal EMA decay $\approx 0.99$ per group; decision context width 256 over at most 64 recent summaries. The live bank has no 64-group limit. \\
Scoring \& checks & Conditional MLP of hidden width 512; 512-token check interval. The inference budget applies at decode checks; prefill also supplies arrival features. \\
Dual-Delta extension & $S{:}512\times512$ and $D{:}64\times512$ in FP32 (1.125\,MiB/session combined); $c_\alpha{=}0.008$. Update projections account for 0.56M parameters, or 1.51M including the additional readouts and relations. \\
SWE budget \& protection & $(\rho_0,\rho_{\min},\tau_r)=(1.0,0.4,3.0)$; initial prompt protected up to 8,192 tokens; latest 32 tokens protected. \\
Serving memory pool & FP8 KV cache, 16\,KiB/token/rank; FP32 recurrent state, $\approx$73.4\,MiB/slot/rank; shared 28\,GiB/rank VMM elastic arena with up to 63 recurrent-state slots. The 43\,GiB/GPU cap includes this arena, model weights, and runtime workspaces. \\
\bottomrule
\end{tabularx}
\end{table}

\section{Extended Benchmark Details}

\subsection{SWE-Bench Pro V2 Costs by Length and Delayed Rereads}\label{app:per_round}\label{app:rereads}

We rank the 642 SWE-Bench Pro V2 tasks by peak logical context length under Default \fullkv{} and split them into three groups of 214 (rounded ranges: 2--49k, 49--77k and 78--238k tokens). Table~\ref{tab:paired_cost} reports mean workload per tertile using the same task grouping across policies.

\begin{table}[!ht]
\centering
\caption{\textbf{SWE-Bench Pro V2 interaction costs by Default \fullkv{} length tertile.} Each column reports a mean over all 214 tasks in that group. Rereads counts delayed exact rereads (defined in this section).}
\label{tab:paired_cost}
\small
\setlength{\tabcolsep}{0pt}
\begin{tabular*}{\linewidth}{@{\extracolsep{\fill}}l rrr rrr rrr rrr@{}}
\toprule
 & \multicolumn{3}{c}{Turns} & \multicolumn{3}{c}{Tool calls} & \multicolumn{3}{c}{Total Input (M)} & \multicolumn{3}{c}{Rereads} \\
\cmidrule(lr){2-4}\cmidrule(lr){5-7}\cmidrule(lr){8-10}\cmidrule(lr){11-13}
Policy & Short & Med. & Long & Short & Med. & Long & Short & Med. & Long & Short & Med. & Long \\
\midrule
Default \fullkv{} & 26.7 & 45.9 & 80.3 & 38.5 & 63.0 & 104.0 & 0.57 & 1.67 & 5.55 & 0.00 & 0.00 & 0.00 \\
Elastic \fullkv{} & 30.8 & 46.1 & 74.2 & 43.3 & 63.6 & 96.4 & 0.86 & 1.88 & 4.97 & 0.00 & 0.00 & 0.00 \\
\midrule
Sink+Recent & 36.2 & 57.1 & 93.5 & 49.3 & 74.2 & 113.9 & 1.20 & 2.84 & 7.52 & 0.33 & 0.85 & 1.38 \\
\textbf{\kvbase{}} & 31.8 & 48.8 & 79.4 & 41.3 & 60.9 & 93.1 & 0.96 & 2.28 & 6.04 & 0.07 & 0.14 & 0.18 \\
\textbf{\kvdual{}} & 30.5 & 49.3 & 79.6 & 39.5 & 61.2 & 93.5 & 0.84 & 2.24 & 5.85 & 0.03 & 0.15 & 0.31 \\
\bottomrule
\end{tabular*}
\end{table}

To quantify repeated inspection across all 642 tasks, we count \emph{eligible reads} starting with \texttt{cat}, \texttt{sed -n}, \texttt{head}, \texttt{tail}, \texttt{grep} or \texttt{rg} (optionally after a directory change, excluding test runs and output redirection) that return at least 80 characters. A \emph{delayed reread} repeats the exact command and untrimmed output after at least ten intervening tool actions. Table~\ref{tab:rereads_all} summarizes delayed rereads per policy; this exact-match filter misses narrower follow-up queries and can include deliberate verification.

\begin{table}[!ht]
\centering
\caption{\textbf{Delayed exact rereads over 642 SWE-Bench Pro V2 tasks per policy.} Tasks counts tasks with at least one delayed reread.}
\label{tab:rereads_all}
{\small
\begin{tabular*}{\textwidth}{@{\extracolsep{\fill}}lrrrr@{}}
\toprule
Policy & Eligible reads & Rereads & Tasks & Per 1,000 reads \\
\midrule
Default \fullkv{} & 13,673 & 0 & 0 & 0.0 \\
Elastic \fullkv{} & 13,633 & 0 & 0 & 0.0 \\
Random & 19,341 & 350 & 182 & 18.1 \\
R-KV & 26,455 & 527 & 240 & 19.9 \\
CommitKV & 20,443 & 201 & 140 & 9.8 \\
Sink+Recent & 19,333 & 548 & 249 & 28.3 \\
\textbf{Base} & 14,236 & 82 & 64 & 5.8 \\
\textbf{Dual-Delta} & 14,019 & 106 & 79 & 7.6 \\
\bottomrule
\end{tabular*}}
\end{table}

\subsection{LOCA-bench Protocol}\label{app:loca}

We evaluate the \href{https://github.com/hkust-nlp/LOCA-bench/tree/8b6fac49d9edd92922593e703b74ea255357c3ec}{official LOCA-bench tasks and evaluators}~\citep{locabench} in isolated workspaces across 15 environments with five initial states per scale (75 tasks each at 16K and 32K environment sizes). Our ReAct agent retains reasoning with a 262,144-token context window, protects up to 24,576 initial prompt tokens, allows up to 32,768 output tokens per reply, and enforces per-task limits of 500 tool calls, 550 steps and four hours. Eviction rates divide accepted evicted KV positions by total controller-confirmed prefix lengths across cache lifetimes and are averaged equally across all 75 tasks.

%% file: sections/10_mechanism_tests.tex
\section{Fixed-Trajectory Mechanism and Ablation Details}

\subsection{Controller Interventions and Matched Checkpoints}\label{app:interventions}

Table~\ref{tab:kl_ablation} compares Base and Dual-Delta across matched checkpoints on Dev80; masking trained Dual-Delta readouts for $S$, $D$, or both at step~1700 raises KL by 2.43\%, 0.55\%, or 2.54\% (testing frozen-readout dependence rather than independent training). Table~\ref{tab:mechanism_interventions} reports full step~1700 input-removal, recent-window substitution, fixed-budget, and baseline comparisons, each paired against its own unmasked replay control. For donor substitutions, donors share the domain, differ in repository group for coding tasks, and are no further along in tokens; both substitutions leave $>94\%$ Jaccard overlap in surviving unprotected groups. Fixing the scorer's budget vector to the training-mean check recovers 98.76\% of the loss from removing the budget projection (when recent inputs are disabled) and retains 74.0\% of Base's KL advantage over R-KV. For heuristic comparisons, R-KV uses the last eight queries at each 512-token check, and our CommitKV adaptation scans up to 64 recent 16-token pages per turn with lowest-impact fallback; learned policies match CommitKV's smaller eviction counts in the bottom block.

\begin{table}[!ht]
\centering
\caption{\textbf{Matched training runs.} Forward KL in nats per assistant target on Dev80 at three checkpoints.}
\label{tab:kl_ablation}
{\small
\begin{tabular*}{0.79\textwidth}{@{\extracolsep{\fill}}l rrr@{}}
\toprule
Controller & Step 1650 & Step 1700 & Step 2050 \\
\midrule
\textbf{\kvbase{}} & 0.022168 & 0.022110 & 0.022525 \\
\textbf{\kvdual{}} & 0.022522 & 0.022342 & 0.022016 \\
\bottomrule
\end{tabular*}}
\end{table}

\begin{table}[!ht]
\centering
\caption{\textbf{Forward KL at step~1700 on 80 trajectories.} Wins count trajectories with lower KL than the indicated reference.}
\label{tab:mechanism_interventions}
{\small
\setlength{\tabcolsep}{0pt}
\begin{tabular*}{\textwidth}{@{\extracolsep{\fill}}l r r l@{}}
\toprule
Policy or intervention & Evict \% & Forward KL & Comparison \\
\midrule
\multicolumn{4}{@{}l}{\textit{Scorer inputs removed from Base}} \\
Unmodified & 49.61 & 0.022164 & Reference \\
Without recent cross-attention & 49.61 & 0.023182 & $+4.59\%$ \\
Without the latest summary in the query & 49.61 & 0.025216 & $+13.77\%$ \\
Without both recent paths & 49.61 & 0.029944 & $+35.10\%$ \\
\quad Also without budget projection & 49.61 & 0.048419 & Cumulative removal \\
\quad Also without position features & 49.61 & 0.064265 & Static group index only \\
\midrule
\multicolumn{4}{@{}l}{\textit{Recent windows supplied to Base}} \\
Current window & 49.61 & 0.022140 & Reference \\
Previous window & 49.61 & 0.022215 & $+0.34\%$ \\
Matched window from another trajectory & 49.61 & 0.022199 & $+0.26\%$ \\
\midrule
\multicolumn{4}{@{}l}{\textit{Budget features supplied to Base}} \\
Live, both recent paths enabled & 49.61 & 0.022177 & Reference with recent inputs \\
Fixed, both recent paths enabled & 49.61 & 0.022034 & $-0.65\%$ \\
Live, both recent paths disabled & 49.61 & 0.029854 & Reference without recent inputs \\
Fixed, both recent paths disabled & 49.61 & 0.030085 & $98.76\%$ recovery \\
Removed, both recent paths disabled & 49.61 & 0.048499 & Projection absent \\
\midrule
\multicolumn{4}{@{}l}{\textit{Standard quotas, with R-KV as reference}} \\
Sink+Recent & 49.61 & 0.060311 & Oldest eligible groups \\
Random & 49.61 & 0.051416 & Mean over three seeds \\
R-KV & 49.61 & 0.052711 & Reference \\
\textbf{\kvbase{}} & 49.61 & 0.022142 & $57.99\%$ lower; 73/80 wins \\
\textbf{\kvdual{}} & 49.61 & 0.022319 & $57.66\%$ lower; 73/80 wins \\
\midrule
\multicolumn{4}{@{}l}{\textit{Quotas matched to actual CommitKV evictions}} \\
CommitKV & 36.69 & 0.064361 & Reference \\
\textbf{\kvbase{}} & 36.69 & 0.011956 & $81.42\%$ lower; 80/80 wins \\
\textbf{\kvdual{}} & 36.69 & 0.012037 & $81.30\%$ lower; 80/80 wins \\
\bottomrule
\end{tabular*}}
\end{table}

\subsection{Measuring Evidence Retention at First Reuse}\label{app:reuse}

On the 32 Dev80 coding trajectories, we extract repository-relative file paths and code identifiers attributable to a source file (from single-file commands, search hits, or diff headers), excluding ambiguous attributions, earlier mentions, and sources modified before reuse. Reuse is the first subsequent verbatim occurrence in an assistant reply among fields introduced by a single tool call and eligible for eviction at a positive quota (173 fields across 29 trajectories; only evaluation uses future occurrences).

For reuse starting at token $i$, we check which KV groups are live when predicting it at position $i-1$. Each occurrence is paired where possible with nearby non-overlapping text in the same tool return of equal token length and starting offset modulo eight, comparing survival of at least one complete field copy against at least one complete control span (Table~\ref{tab:evidence_reuse}). Across the 93 matched delayed uses, Base preserves 69 fields and 57 controls versus 35 and 39 for R-KV (excess $16/93 = 17.2$ points). Literal KV survival does not by itself prove causal reliance during generation.

\begin{table}[!ht]
\centering
\caption{\textbf{Evidence at first reuse.} Base and R-KV columns count intact fields. Excess is the difference in retention rates between policies for fields minus that for control spans, in percentage points, on matched cases only.}
\label{tab:evidence_reuse}
{\small
\begin{tabular*}{\textwidth}{@{\extracolsep{\fill}}lrrrrr@{}}
\toprule
First use & Fields & Base & R-KV & Matched & Excess (pp) \\
\midrule
Next reply & 35 & 35 & 34 & 31 & $0.0$ \\
After an intervening reply & 138 & 99 & 40 & 93 & $17.2$ \\
\midrule
File paths & 122 & 92 & 47 & 73 & $9.6$ \\
Code identifiers & 51 & 42 & 27 & 51 & $17.6$ \\
\midrule
All first uses & 173 & 134 & 74 & 124 & $12.9$ \\
\bottomrule
\end{tabular*}}
\end{table}

%% file: sections/11_hard51_timing.tex
\section{System Architecture, Trace Replay, and Hard-51 Timing}

\subsection{Elastic Memory Pool and Trace-Replay Overhead}\label{app:vmm}\label{app:system_details}

\begin{figure}[!ht]
\centering
\includegraphics[width=0.92\textwidth]{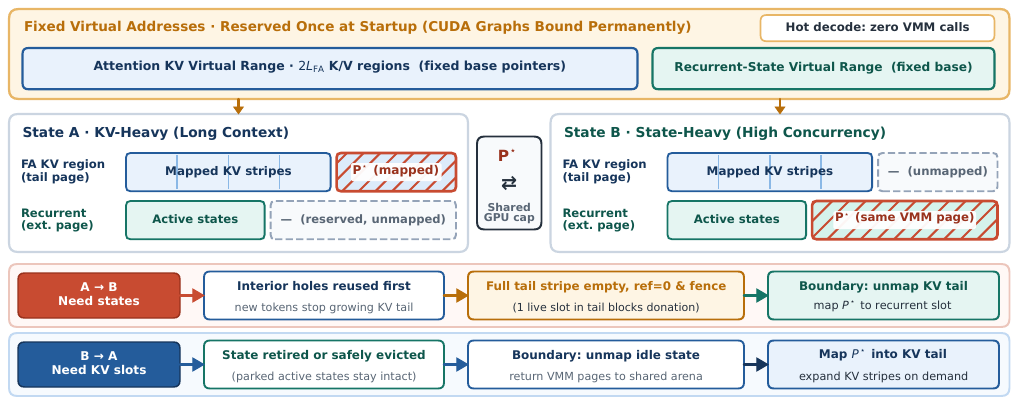}
\caption{\textbf{Sharing memory across attention and recurrent layers.} The scheduler remaps physical pages at safe boundaries. Fixed virtual addresses preserve tensor pointers and captured CUDA graphs.}
\label{fig:vmm_arena}
\end{figure}

Figure~\ref{fig:vmm_arena} illustrates how the shared virtual memory arena remaps physical pages across full-attention and recurrent layers at safe boundaries without breaking captured CUDA graphs. Table~\ref{tab:overhead} breaks down latency, selector overhead, re-prefill, and peak VRAM for the eight 24-turn traces in Figure~\ref{fig:scalability}. For Tuned \fullkv{}, we enable SGLang's \texttt{extra\_buffer\_lazy} strategy and cap the GDN pool at $4C$ slots (96, 128, and 192 slots for $C=24,32,48$, and 56 slots at $C=14$ on Hard-51), using the same 0.82 static memory fraction as Default \fullkv{}.

\begin{table}[!ht]
\centering
\caption{\textbf{Replay under a 43\,GiB cap per GPU.} Decode is mean GPU step latency. Selector is host time per decision boundary. As in Figure~\ref{fig:motivation}b, Re-prefill counts excess tokens as a fraction of all prefill tokens.}
\label{tab:overhead}
\small
\begin{tabular}{@{}l r rrrr@{}}
\toprule
Method & $C$ & Decode (ms) & Selector (ms) & Re-prefill (\%) & VRAM (GiB) \\
\midrule
Default \fullkv{} & 16 & 33.6 & --- & 6.00 & 41.4 \\
Elastic \fullkv{} & 16 & 32.1 & 0.0 & 0.00 & 28.0 \\
Random & 16 & 28.4 & 1.3 & 0.00 & 22.5 \\
R-KV & 16 & 30.2 & 77.0 & 0.00 & 25.3 \\
\textbf{\kvbase{}} & 16 & 28.6 & 34.8 & 0.00 & 23.3 \\
\textbf{\kvdual{}} & 16 & 28.7 & 39.4 & 0.00 & 23.4 \\
\midrule
Elastic \fullkv{} & 48 & 43.1 & 0.0 & 3.07 & 42.6 \\
Random & 48 & 40.9 & 1.3 & 0.00 & 36.2 \\
R-KV & 48 & 46.6 & 79.0 & 0.00 & 41.8 \\
\textbf{\kvbase{}} & 48 & 41.8 & 20.7 & 0.00 & 37.2 \\
\textbf{\kvdual{}} & 48 & 41.9 & 22.9 & 0.00 & 37.9 \\
\bottomrule
\end{tabular}
\end{table}

\subsection{Hard-51 Concurrency Calibration and Timing}\label{app:timing}

For each policy, we calibrate the number of concurrent agent sessions $C$ on two traces drawn from the 591 SWE-Bench Pro V2 tasks outside Hard-51, replaying their prefixes under the 43\,GiB/GPU cap without using task verdicts. We select the highest-throughput $C$ that avoids heavy recomputation ($<20\%$ excess prefill) and repeated session preemption, preferring lower recomputation and smaller $C$ within 3\% of peak throughput. All runs share the same task order and seed schedule; in Run~2, R-KV was lowered from $C{=}28$ to $C{=}24$ after exceeding the memory.

\begin{table}[!ht]
\centering
\caption{\textbf{Hard-51 batch times and verified solutions.} $C$ is the calibrated concurrency; $T_j$ is the time in minutes from first dispatch to completion $j$; $\Delta_6=T_{51}-T_{45}$ and $\Delta_1=T_{51}-T_{50}$. Solved/h uses the unrounded batch duration. Run~$3^*$ is a standalone diagnostic repeat of Dual-Delta under the same schedule.}
\label{tab:hard51_times}
\small
\setlength{\tabcolsep}{0pt}
\begin{tabular*}{\linewidth}{@{\extracolsep{\fill}}l rr rrrr rr r rr@{}}
\toprule
Configuration & Run & $C$ & $T_{40}$ & $T_{45}$ & $T_{50}$ & $T_{51}$ & $\Delta_6$ & $\Delta_1$ & Hours & Solved & Solved/h \\
\midrule
\multirow{2}{*}{Default \fullkv{}} & 1 & 8 & 269.3 & 296.7 & 334.4 & 334.5 & 37.8 & 0.17 & 5.58 & 37 & 6.64 \\
 & 2 & 8 & 221.4 & 250.3 & 296.5 & 308.4 & 58.1 & 11.89 & 5.14 & 37 & 7.20 \\
\multirow{2}{*}{Tuned \fullkv{}} & 1 & 14 & 253.5 & 275.1 & 312.4 & 329.0 & 53.9 & 16.59 & 5.48 & 39 & 7.11 \\
 & 2 & 14 & 296.4 & 311.7 & 345.8 & 381.1 & 69.4 & 35.33 & 6.35 & 38 & 5.98 \\
\multirow{2}{*}{Elastic \fullkv{}} & 1 & 18 & 138.1 & 149.5 & 186.7 & 200.3 & 50.8 & 13.61 & 3.34 & 34 & 10.18 \\
 & 2 & 18 & 135.0 & 154.7 & 192.2 & 195.5 & 40.8 & 3.26 & 3.26 & 39 & 11.97 \\
\midrule
\multirow{2}{*}{Random} & 1 & 40 & 132.4 & 138.7 & 168.7 & 170.2 & 31.5 & 1.53 & 2.84 & 29 & 10.22 \\
 & 2 & 40 & 124.4 & 138.1 & 158.5 & 181.6 & 43.5 & 23.08 & 3.03 & 34 & 11.23 \\
\multirow{2}{*}{Sink+Recent} & 1 & 28 & 105.9 & 126.8 & 165.1 & 167.7 & 40.9 & 2.55 & 2.79 & 35 & 12.52 \\
 & 2 & 28 & 111.7 & 119.6 & 138.9 & 144.1 & 24.5 & 5.27 & 2.40 & 32 & 13.32 \\
\multirow{2}{*}{R-KV} & 1 & 28 & 209.0 & 228.0 & 261.7 & 305.0 & 77.0 & 43.33 & 5.08 & 33 & 6.49 \\
 & 2 & 24 & 233.0 & 249.7 & 281.4 & 285.2 & 35.5 & 3.85 & 4.75 & 32 & 6.73 \\
\multirow{2}{*}{CommitKV} & 1 & 24 & 243.4 & 266.7 & 311.0 & 318.3 & 51.5 & 7.26 & 5.30 & 35 & 6.60 \\
 & 2 & 24 & 245.4 & 272.7 & 288.0 & 350.2 & 77.5 & 62.23 & 5.84 & 37 & 6.34 \\
\midrule
\multirow{2}{*}{\textbf{\kvbase{}}} & 1 & 40 & 103.3 & 110.3 & 124.4 & 129.4 & 19.1 & 5.06 & 2.16 & 33 & 15.30 \\
 & 2 & 40 & 107.4 & 116.7 & 127.8 & 138.3 & 21.6 & 10.52 & 2.31 & 37 & 16.05 \\
\multirow{3}{*}{\textbf{\kvdual{}}} & 1 & 40 & 104.6 & 116.5 & 121.5 & 135.7 & 19.3 & 14.22 & 2.26 & 35 & 15.47 \\
 & 2 & 40 & 109.6 & 118.2 & 145.2 & 189.6 & 71.4 & 44.39 & 3.16 & 33 & 10.44 \\
 & $3^*$ & 40 & 104.6 & 114.8 & 134.8 & 202.3 & 87.4 & 67.49 & 3.37 & 40 & 11.87 \\
\bottomrule
\end{tabular*}
\end{table}

\begin{figure}[!ht]
\centering
\includegraphics[width=0.98\linewidth]{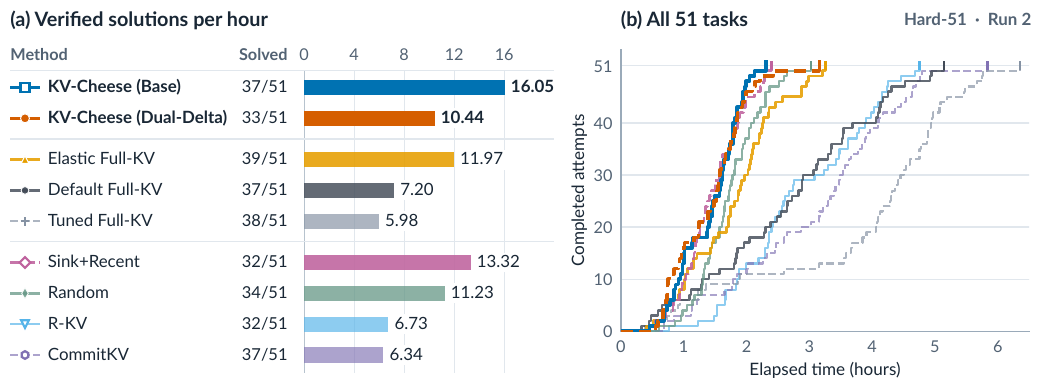}
\caption{\textbf{Hard-51, Run~2.} \textbf{(a)} Verified solutions per hour over the full batch. \textbf{(b)} Cumulative completions at worker exit, including unsuccessful attempts. }
\label{fig:completion_r2}
\end{figure}

\paragraph{Tail latency.}
Table~\ref{tab:hard51_times} and Figure~\ref{fig:completion_r2} show that single-task tail latency can dominate batch makespan: Dual-Delta tracks Base closely through 45 completions across all three runs, before a single straggler task dominated by tool execution extends total wall time in Runs~2 and~$3^*$.